# Numerical evaluation of extended phase graph simulations of bulk motion in single-shot turbo spin echo against a Bloch reference

**Chenguang Zhao[1]; Zachary Barr[1]; George Koberlein[1]**

[1]Nemours Children’s Health, Orlando, FL, USA

## Abstract

This work is to evaluate the extended phase graph (EPG) framework for simulating bulk motion in digital phantoms by comparison with Bloch simulation. Phantom voxels were modeled as Lagrangian material elements. Gradient and trajectory dependent motion phase was incorporated into configuration state evolution and sample wise signal formation, together with sinc modulation for rectangular voxels and $T_2/T_2'$ weighting. EPG and isochromat ensemble Bloch simulations were compared for a turbo spin echo sequence with variable refocusing flip angles. Sinusoidal translations were applied to a five-voxel phantom, and pulsed rotations to a BrainWeb phantom at different times relative to central k-space acquisition. Without motion, relative image errors between EPG and Bloch simulations were 2.0% for the five-voxel phantom and 3.4% for the BrainWeb phantom. For translations along the phase encoding and readout directions, the approaches produced closely matched artifact patterns, with image errors of 5.7% and 7.6% and corresponding echo center magnitude errors of 0.12% and 0.49%, respectively. For BrainWeb rotations of 2°–10°, both methods reproduced the dependence of motion artifacts on rotation amplitude and timing, with image errors of 4.9%–14.8%. For 64 × 64 simulations, EPG was approximately 15.9- and 2.3-fold faster than Bloch simulation in the BrainWeb and five-voxel experiments, respectively. EPG and isochromat ensemble Bloch simulations produced similar artifact patterns for prescribed bulk translation and for rotation modeled using the same voxel center approximation in both methods. The EPG implementation ran faster in the cases tested, supporting its use for investigating motion artifacts in turbo spin echo.

# 1 Introduction

MRI motion simulation commonly relies on numerical integration of the Bloch equations for ensembles of isochromats. This approach accommodates arbitrary pulse sequence waveforms and isochromat trajectories but becomes computationally expensive for multidimensional phantoms and long pulse trains[1–3]. Extended phase graph (EPG) methods instead represent voxel magnetization using configuration states, enabling efficient simulation of sequences with repeated RF pulses, including turbo spin echo (TSE)[4–6]. Conventional EPG treatments principally address stationary systems or microscopic motion[4,6,7]. Recent developments in the phase distribution graph (PDG) framework allow arbitrary RF timing[8], and authors reported a pilot study incorporating bulk motion in the PDG framework[9] . Here, we focus on how closely an EPG implementation of bulk motion agrees with isochromat ensemble Bloch simulation for TSE.

We formulate motion in the reference frame of a digital phantom by treating each voxel as a Lagrangian material element[10] . We incorporate the motion induced phase during configuration state evolution and when forming individual analog-to-digital converter (ADC) samples. We evaluate the EPG implementation against isochromat ensemble Bloch simulation for TSE with variable refocusing flip angles, using translational and rotational motion in two digital phantoms.

# 2 Theory

## 2.1 EPG formulation

Within a voxel, transverse and longitudinal magnetization are represented by Fourier domain configuration coefficients $F_n$ and $Z_n$, respectively, where $n \in \mathbb{Z}$ denotes the signed configuration order. The state matrix stores $F_n$, $F_{-n}^*$, and $Z_n$ for $n = 0, \ldots, N$, where $*$ denotes complex conjugation and $N$ is the maximum retained order. RF mixing redistributes magnetization among states of equal order, gradients shift states between orders, and relaxation attenuates the states. Following Weigel[4] , the states are assembled into the state matrix

$$\Omega^{(\ell)} = \begin{bmatrix} F_0 & F_1 & & F_N \\ F_0^* & F_{-1}^* & \cdots & F_{-N}^* \\ Z_0 & Z_1 & & Z_N \end{bmatrix}_{t=t_\ell} .$$

Here, $\ell$ indexes the simulation time points. Although the matrix stores only the nonnegative column indices, its first and second rows together represent transverse coefficients of both positive and negative configuration orders. Evolution over one simulation interval is written as

$$\Omega^{(\ell+1)} = E_\ell S_\ell J_\ell T_\ell \Omega^{(\ell)}. \tag{1}$$

The operators $T_\ell, S_\ell, J_\ell$ and $E_\ell$ describe RF mixing, configuration state shifting, motion induced phase, and relaxation over the interval from $t_\ell$ to $t_{\ell+1}$, respectively. RF mixing is applied when an RF event occurs; otherwise, $T_\ell$ is the identity operator. The motion operator is $J_\ell = J(t_\ell, t_{\ell+1})$, which is defined in Eq.3. Diffusion is not included.

The motion operator $J$ applies conjugate phase factors to the stored transverse entries $F_n$ and $F_{-n}^*$, while leaving $Z_n$ unchanged: $J = diag\{e^{i2\pi\Delta\phi_{motion}}, e^{-i2\pi\Delta\phi_{motion}}, 1\}$. Under the uniform intravoxel displacement assumption described below, the motion induced phase $\Delta\phi_{motion}$ is independent of the configuration state order $n$. It is determined by the gradient waveform and displacement history, or equivalently by the local k-space trajectory, endpoint displacement, and velocity history, as derived in the following section.

## 2.2 Motion induced phase formulation

Each phantom voxel is treated as a Lagrangian material point[10] with reference coordinate $\boldsymbol{R}$ and time dependent physical position $\boldsymbol{r}(\boldsymbol{R}, t)$. The reference coordinate $\boldsymbol{R}$ labels the voxel and equals its initial position: $\mathbf{r}(\mathbf{R}, 0) = \mathbf{R}$. Position and reference coordinates are vector valued in multidimensional simulations. Their explicit dependence on the material label is omitted below for clarity, thus $\mathbf{r}(t) \equiv \mathbf{r}(\mathbf{R}, t),$ and $\boldsymbol{r}(0) = \boldsymbol{R}.$

For any isochromat, the motion induced phase accumulated during a time interval $[t_1, t_2]$ can be represented by

$$\Delta\phi_{motion}(t_1, t_2) = \int_{t_1}^{t_2} \boldsymbol{G}(\tau) \cdot (\boldsymbol{r}(\tau) - \boldsymbol{r}(0)) d\tau, \tag{2a}$$

or equivalently, using the velocity and k-space form (Appendix A)

$$\Delta\phi_{motion}(t_1, t_2) = \Delta\boldsymbol{k}(t_2) \cdot \boldsymbol{d}(t_2) - \int_{t_1}^{t_2} \Delta\boldsymbol{k}(t) \cdot \boldsymbol{v}(t)\, dt, \tag{2b}$$

where the local k-space trajectory $\Delta\boldsymbol{k}(t) = \boldsymbol{k}(t) - \boldsymbol{k}(t_1)$ begins at zero, displacement $\boldsymbol{d}(t) = \boldsymbol{r}(t) - \boldsymbol{R}$ is measured from the reference position, and velocity $\boldsymbol{v}(t)$ is evaluated along the voxel trajectory. Motion is approximated as a uniform displacement within each voxel: the voxel center follows the prescribed trajectory, while intravoxel offsets remain fixed in the scanner frame. Under this approximation, all isochromats within a voxel accumulate the same motion induced phase, allowing $\Delta\phi_{motion}(t_1, t_2)$ to be applied as a voxel level phase update. For rotational motion, this neglects rotation of the intravoxel geometry. The corresponding interval specific motion phase operator is

$$J(t_1, t_2) = diag\{e^{i2\pi\Delta\phi_{motion}(t_1,t_2)}, e^{-i2\pi\Delta\varphi_{motion}(t_1,t_2)}, 1\}. \tag{3}$$

In these equations, units are chosen to be consistent with Pulseq: k-space, position, velocity, and gradient are expressed in $m^{-1}$, m, m/s, and Hz/m, respectively. The gyromagnetic ratio is therefore absorbed into the gradient and k-space definitions.

## 2.3 Acquisition signal formulation

### 2.3.1 Sinc modulation on ADC signals

During readout, encoding gradients place ADC samples at continuous spatial frequencies relative to the discrete EPG states. Both can be represented using a normalized k-space coordinate. For voxel dimension $\Delta x_d$ along one direction $d \in \{x, y, z\}$, a spatial frequency of $\Delta k_d = \Delta x_d^{-1}$ corresponds to one phase cycle across the voxel, and the normalized coordinate is defined as $\kappa_d = k_d \Delta x_d$. For the transverse coefficient $F_n$ with signed configuration order $n = -N, \cdots, N$, the total normalized spatial frequency combines the configuration state frequency and the continuous encoding offset:

$$\kappa_{n,d}(t) = n\Delta\kappa_{state,d} + \kappa_{ADC,d}(t)$$

where $\Delta\kappa_{state,d}$ is the normalized spacing between adjacent configuration states and $\kappa_{ADC,d}(t)$ is the additional continuous offset introduced by the encoding gradients at ADC sample time $t$. The intravoxel phase distribution associated with this total spatial frequency can then be accounted for using sinc modulation[11]. The corresponding state modulation is

$$S_n(t) = \prod_{d\in\{x,y,z\}} sinc\left(n\,\Delta\kappa_{state,d} + \kappa_{ADC,d}(t)\right). \tag{4}$$

At zero ADC offset, these coordinates reduce to the EPG state lattice.

### 2.3.2 $T2$ and $T2'$ decay over sample acquisition

Let $t$ denote the ADC sample time and $t_{c,e}$ the center time of echo $e$. The additional $T_2$ weighting, besides that already included in the EPG evolution, during readout is

$$W_{T_2,e}^{\text{sampling}}(t) = \exp\left(-\frac{t - t_{c,e}}{T_2}\right). \tag{5}$$

This factor equals unity at the echo center. For the TSE sequence and configuration state convention used here, the echo center $T_2'$ weighting is modeled using an effective reversible dephasing time magnitude $|n| \cdot esp/2$, where $esp$ is the echo spacing. The corresponding $T_2'$ weighting is

$$W_{T2',n}^{echo} = e^{-\frac{|n|\cdot esp}{2T2'}},$$

During sampling, the zeroth-order contribution rephases toward and dephases after the echo center, whereas nonzero conjugate states continue to dephase or rephase according to the adopted convention. Their total $T_2'$ weighting is

$$W_{T2',n,e}^{sampling}(t) = \begin{cases} W_{T2',n}^{echo} e^{-(t-t_{c,e})/T2'}, & n > 0, \\ e^{-|t-t_{c,e}|/T2'}, & n = 0, \\ W_{T2',n}^{echo} e^{(t-t_{c,e})/T2'}, & n < 0. \end{cases} \tag{6}$$

These expressions use the adopted branch convention and apply over readout windows in which the nonzero branches do not cross their refocusing points. The absolute value in the zeroth-order term accounts for rephasing before and dephasing after the echo center.

### 2.3.3 Motion phase handling

The configuration state motion phase, calculated using Eq. 2a or its equivalent form, Eq.2b, and incorporated into the evolution in Eq.1 through the motion operator defined in Eq. 3.

Each ADC sample also accumulates motion phase relative to its echo center; this term is evaluated with the same phase integral between the echo center and sample times. For acquisition time $t$ and echo center time $t_{c,e}$, the relative sample phase is

$$\Delta\phi_{motion,e}(t) = \Delta\phi_{motion}(t_{c,e}, t)\,.$$

Reversed limits account automatically for samples acquired before the echo center, where $\Delta\phi_{\mathrm{motion},e}(t_{c,e}) = 0$. The corresponding sample wise phase factor is

$$W_{motion,e}(t) = e^{i2\pi\Delta\phi_{motion,e}(t)}. \tag{7}$$

This factor contains only phase accumulated relative to the echo center; the echo center motion phase is already contained in the evolved configuration states.

### 2.3.4 Total ADC signal

At each echo center, the propagated configuration states contain all preceding relaxation and motion phase (Eq.1 and 3). The ADC signal additionally includes continuous k-space encoding, voxel sinc modulation (Eq.4), $T_2/T_2'$ weighting (Eq.5-6), and sample to echo center motion phase (Eq.7).

For sample time $t$ within echo $e$, the total signal is

$$\begin{aligned} S_e(t) = &\sum_j w_j W_{T_2,j,e}^{sampling}(t) W_{motion,j,e}(t) e^{i2\pi \boldsymbol{k}_{enc,e}(t)\cdot \boldsymbol{R}_j} \\ &\times \sum_{n=-N}^{N} F_{n,j}(t_{c,e}) S_{n,j,e}(t) W_{T_2',n,j,e}^{sampling}(t) \end{aligned} \tag{8}$$

In the absence of motion, this equation is consistent with Eq. (15) of Endres et al. (2024)[8] , in which contributions from different off-resonance frequency components within a voxel are integrated to account for intravoxel dephasing and rephasing. In contrast, the present work simplifies these effects using Eq.6, which models dephasing and rephasing at the voxel level. In Eq.8, the outer sum extends over voxels, with weights $w_j$ including proton density and voxel volume. The inner sum includes the transverse coefficients $F_n$ for all retained signed orders. Sinc modulation and $T_2'$ weighting depend on configuration order and remain inside the state sum, whereas relative $T_2$ weighting and sample wise motion phase are common to all transverse states within a voxel. The EPG magnetization evaluation process for the TSE sequence is illustrated conceptually in Figure 1.

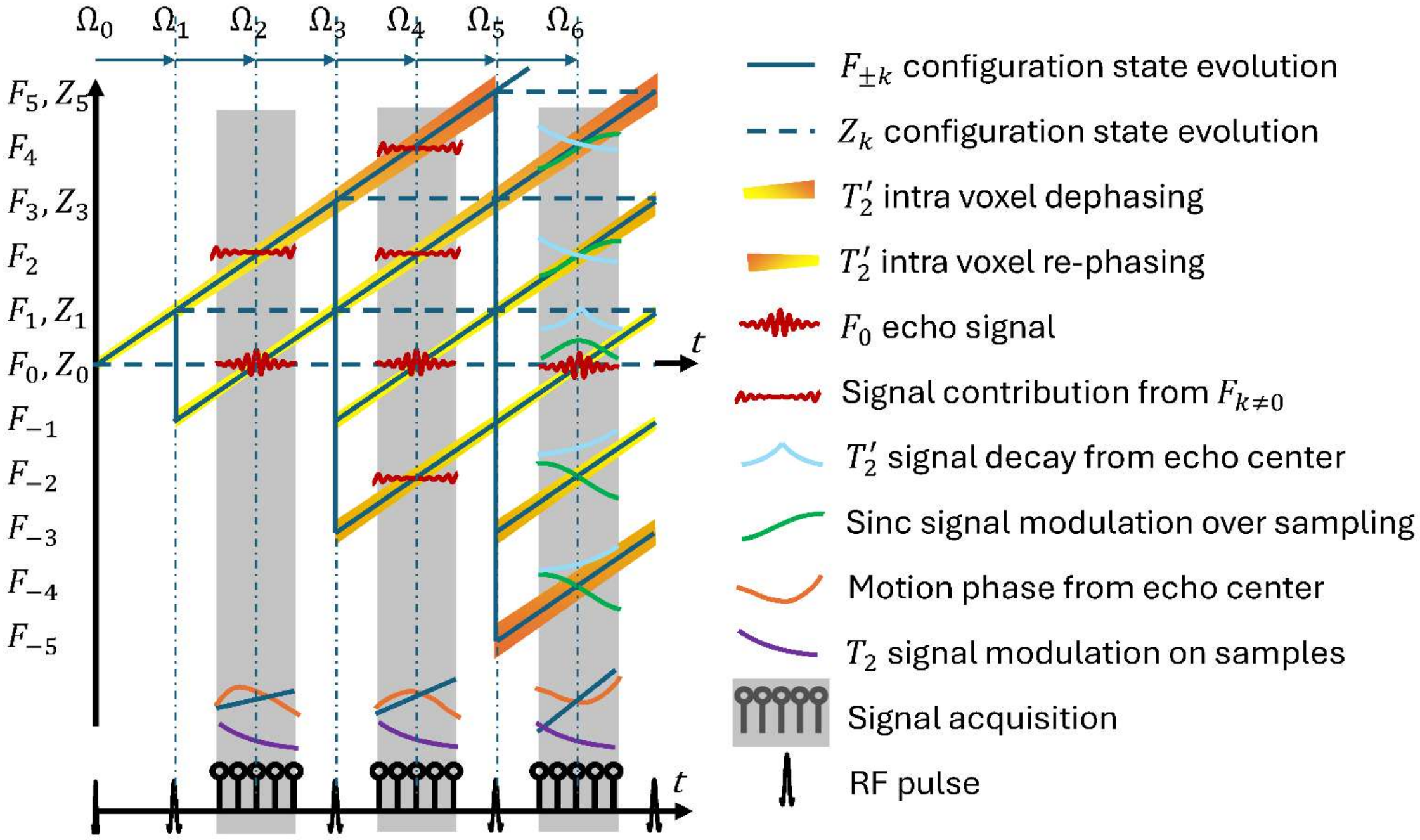

**Figure 1. EPG evolution of magnetization configuration states and sample wise signal modulation during a CPMG TSE acquisition.** A CPMG TSE sequence is used to illustrate the evolution of transverse coefficients $F_n$ for signed configuration orders and $Z_n$ configuration states. The state matrix $\Omega^{(\ell)}$ is evaluated immediately before each RF pulse and at each echo center, with $\ell$ indexing these successive time points. Over each $esp/2$ interval, motion phase updating, configuration state shifting, and relaxation are applied according to Eq.1, with RF mixing included when an RF event occurs. Details of the motion phase calculation and its incorporation into the configuration states are provided in the Theory section (Eq.2-3). Sample wise amplitude and phase modulations during signal acquisition are illustrated conceptually within the shaded acquisition windows. The sinc modulation and $T_2'$ related intravoxel dephasing and rephasing are configuration state dependent and are therefore superimposed on the corresponding $F_n$ state trajectories. In contrast, $T_2$ decay, sample wise motion phase evolution relative to the echo center, and phase encoding are independent of configuration state order and are illustrated separately at the bottom of the diagram. The red traces indicate the $F_0$ echo signal and contributions from $F_{n \neq 0}$ states during readout.

# 3 Methods

The framework was compared with an isochromat ensemble Bloch simulation used as the numerical reference. Both methods simulated the same sequence, phantoms, and prescribed motion trajectories.

## 3.1 Digital phantoms

Each voxel was assigned a reference position, proton density, $T_1$, $T_2$, and $T_2'$. In the Bloch simulation, each voxel contained 1,000 isochromats with Lorentzian distributed off-resonance frequencies to reproduce exponential $T_2'$ decay[8,12] :

$$p(\Delta f) = \frac{1}{\pi} \frac{\Delta f_{\mathrm{HWHM}}}{(\Delta f)^2 + \Delta f_{\mathrm{HWHM}}^2},$$

where the distribution half width at half maximum $\Delta f_{\mathrm{HWHM}}$ is determined by $T_2'$.

The five-voxel phantom contained central and off-center voxels representing white matter, gray matter, CSF, lipid, and muscle and was used to isolate readout- and phase-encoding motion. BrainWeb phantoms[13] were used to evaluate rotational head motion. Chemical shift, spatially varying macroscopic $B_0$ offsets, $B_1$ inhomogeneity, diffusion, flow, and exchange were not modeled. Intravoxel off-resonance dispersion was included through the Lorentzian frequency distribution described above.

## 3.2 Sequence

A single shot variable flip angle TSE sequence was implemented in Pulseq[14] . Refocusing angles were optimized for a Hanning target signal profile[15] . A 64 × 64 matrix was used for the five-voxel translation experiments and BrainWeb rotation experiments, whereas a 128 × 128 matrix was used for the BrainWeb no motion ablation experiment. A MATLAB sequence compiler converted the Pulseq file into piecewise constant segments of approximately 10 microseconds for Bloch simulation. Both implementations used MATLAB GPU arrays on a Dell Precision 7550 laptop with 8 GB GPU memory.

## 3.3 Motion model

We use the same sinusoidal rigid translations and pulsed rotations model models for the simulation. Translation was evaluated separately along the readout and phase encoding directions. BrainWeb rotation about the foot-head axis was applied for 60ms before, centered on, or after acquisition of central k-space, with amplitudes from 2 degrees to 10 degrees. For rotational motion, voxel centers followed rigid body rotation trajectories, while intravoxel offsets remained fixed in the scanner frame. The same voxel center approximation was used in both EPG and Bloch simulations.

## 3.4 Bloch simulation

The reference simulator propagated each isochromat through the compiled sequence using effective field rotation followed by T1/T2 relaxation and longitudinal recovery[2,16] . Motion updated positions were evaluated at each segment midpoint. Tissue properties remained attached to their Lagrangian material points. During ADC events, the complex signal was obtained by summing transverse magnetization over all weighted isochromats.

## 3.5 EPG evolution

EPG interval boundaries were defined by RF pulse centers and echo centers. Configuration state shifting, relaxation, and motion phase updating were applied over each interval, with RF mixing included when an RF event occurred. During ADC, the additional motion phase from echo center to each sample time was evaluated separately.

## 3.6 Validation and error metrics

Validation included a no motion ablation study of sinc and $T_2'$ readout terms, sinusoidal translation of the five-voxel phantom, and pulsed BrainWeb rotation. The translation period was 2s with 4mm amplitude. Rotational motion lasted 60ms and spanned approximately six phase encoding lines, with rotation angle amplitude ranging from 2° to 10°. Agreement in image magnitude and echo center magnitude was quantified using the relative $l_2$ error, which were calculated as

$$\epsilon = \frac{\|I_{EPG} - I_{Bloch}\|_2}{\|I_{Bloch}\|_2}$$

Echo phase differences between the two approaches were summarized by their mean and standard deviation across the echo train, with Bloch simulation serving as the reference.

# 4 Results

The Bloch simulation reference reconstruction used 1000 isochromats per voxel. The ablation experiment performed on the 128 x 128 BrainWeb phantom is displayed in Figure 2. The relative error of the EPG reconstruction compared with Bloch reconstruction was 3.4%. For this experiment, removing $T_2'$ weighting increased the relative $l_2$ error only slightly to 3.5%. Removing sinc modulation from the F0 state increased the error to 7.0%, whereas removing it from all configuration states increased the error to 21.0%. Restricting signal formation to $F_0$ while retaining all configuration states during EPG evolution produced a relative image difference of 0.05% compared with the full EPG reconstruction.

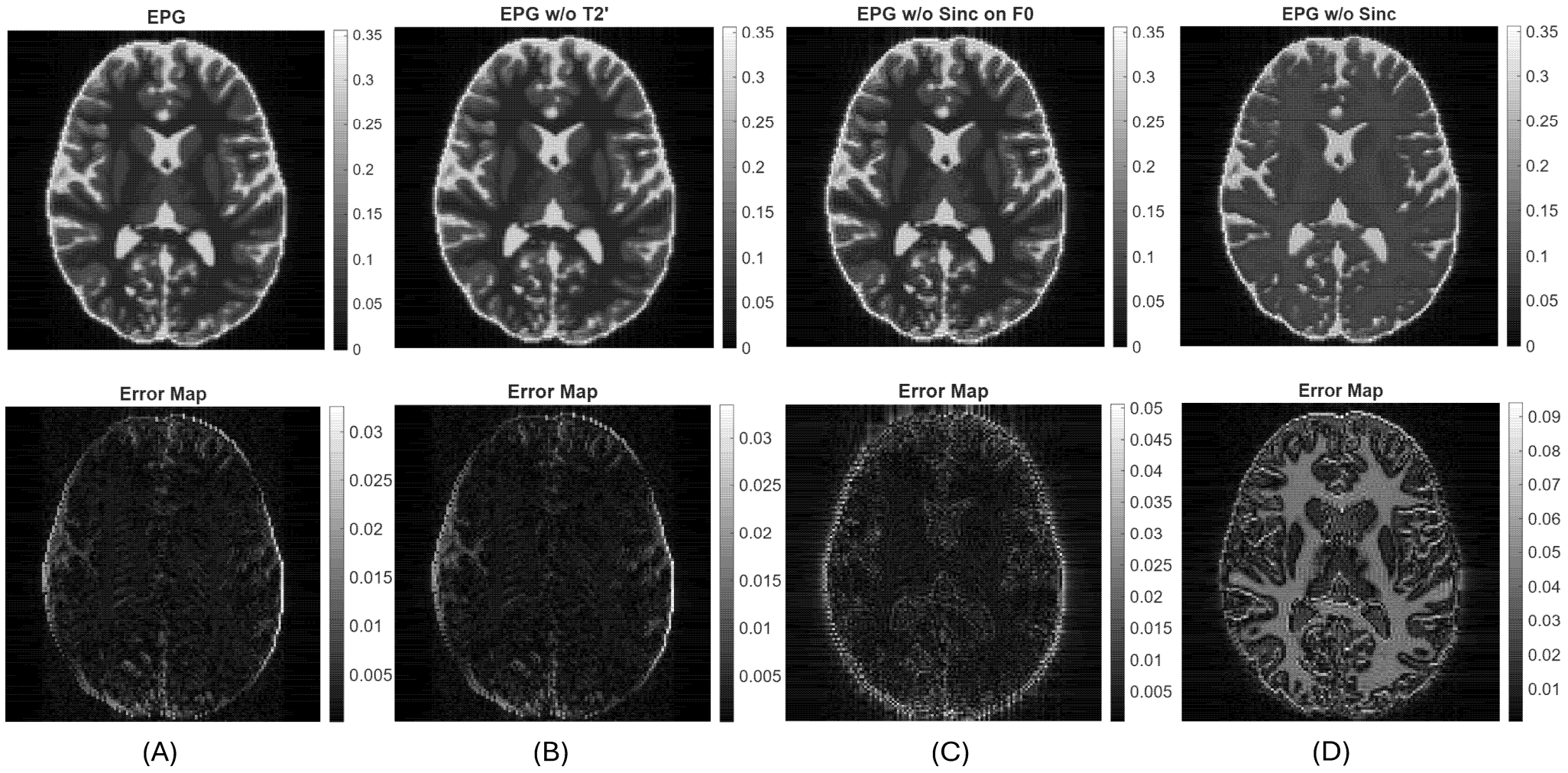

**FIGURE 2. Ablation analysis of the EPG readout model**. Images were reconstructed using (A) the full EPG model, (B) the EPG model without $T_2'$ modulation, (C) the EPG model without sinc modulation of $F_0$ states, and (D) the EPG model without sinc modulation of any configuration state. The relative errors between the EPG and reference Bloch simulations for (A)–(D) were 3.4%, 3.5%, 7.0%, and 21%, respectively. The corresponding relative error maps are shown below the EPG reconstructions.

For the five-voxel phantom without motion, the baseline relative simulation error between EPG and Bloch simulation was 2.0% (Figure 3A). Phase encoding translation produced point spreading along that direction (Figure 3B), whereas readout translation produced smearing in both encoded directions (Figure 3C). EPG and Bloch motion artifact patterns agreed, with relative $l_2$ image errors of 5.7% and 7.6%, respectively. Echo magnitude/phase errors were 0.11%/0.012±0.59° without motion (Figure 3D), 0.12%/0.016±0.60° with phase encoding motion (Figure 3E), and 0.49%/-1.29±9.4° with readout motion (Figure 3F).

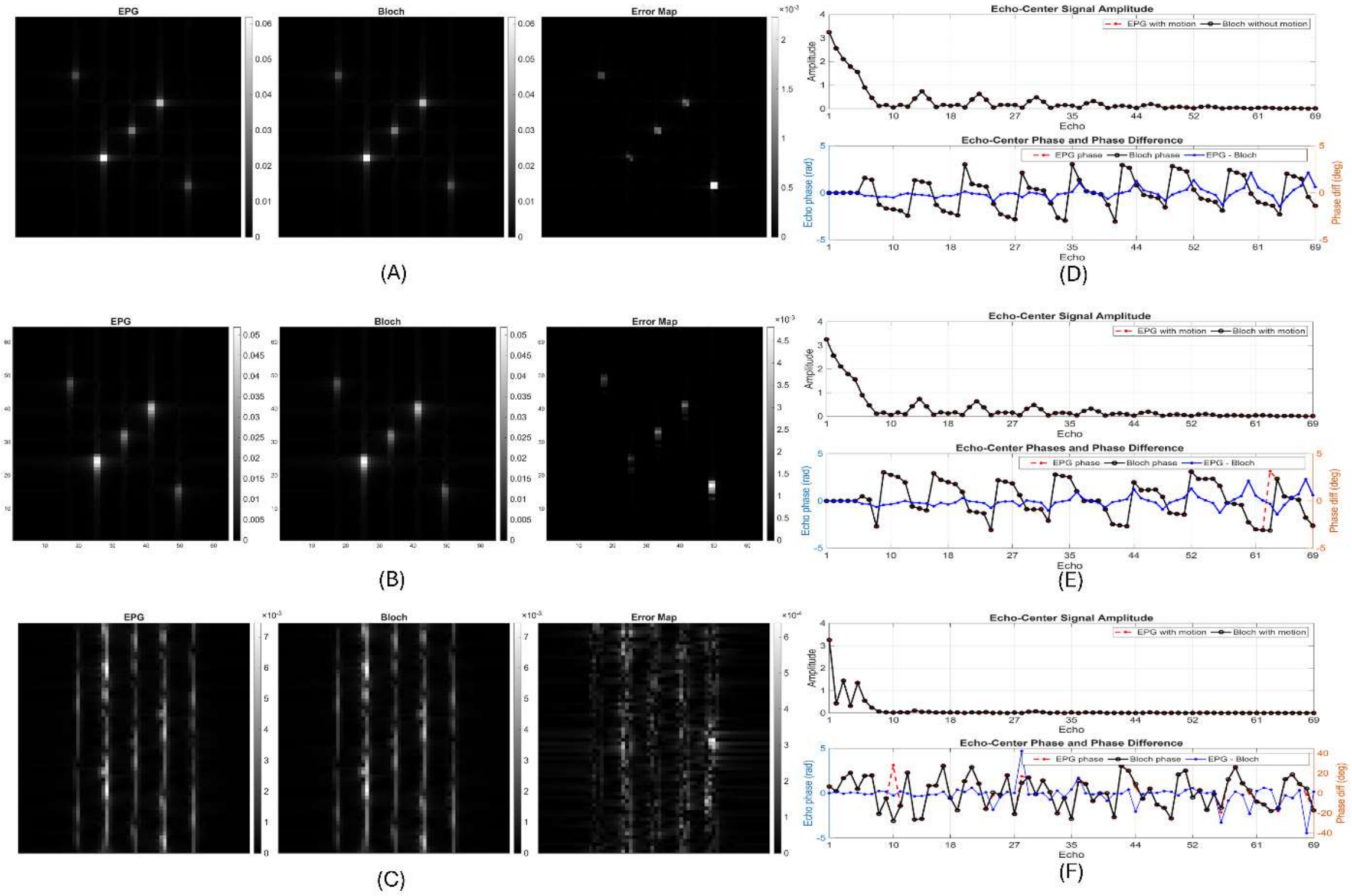

**FIGURE 3. Five-voxel phantom simulations with and without sinusoidal translation**. Translation had a period of 2 s and an amplitude of 4 mm. (A–C) EPG reconstructions, Bloch reconstructions, and error maps for no motion (A), phase encoding translation (B), and readout translation (C). (D–F) Corresponding comparisons of echo center magnitude and phase. Relative $l_2$ echo magnitude errors were 0.11%, 0.12%, and 0.49%, respectively. Corresponding echo phase differences were 0.012 ± 0.59°, 0.016 ± 0.60°, and −1.29 ± 9.4° (mean ± standard deviation).

In the BrainWeb head motion experiment, pulsed sinusoidal rotation was applied about an axis positioned in the posterior brain region. A single 60ms motion cycle occurred before, centered on, or after acquisition of central k-space (Figure 4A), with rotation amplitudes ranging from 2° to 10° in 2° increments. Motion occurring before or centered on central k-space acquisition produced substantial image degradation, whereas motion occurring afterward primarily produced blurring (Figure 4B–D). Relative image errors between EPG and Bloch simulations ranged from 8.5% to 11.4% for motion occurring before central k-space acquisition, from 9.4% to 14.8% for motion centered on it, and from 4.9% to 7.9% for motion occurring afterward. These errors generally increased with rotation amplitude.

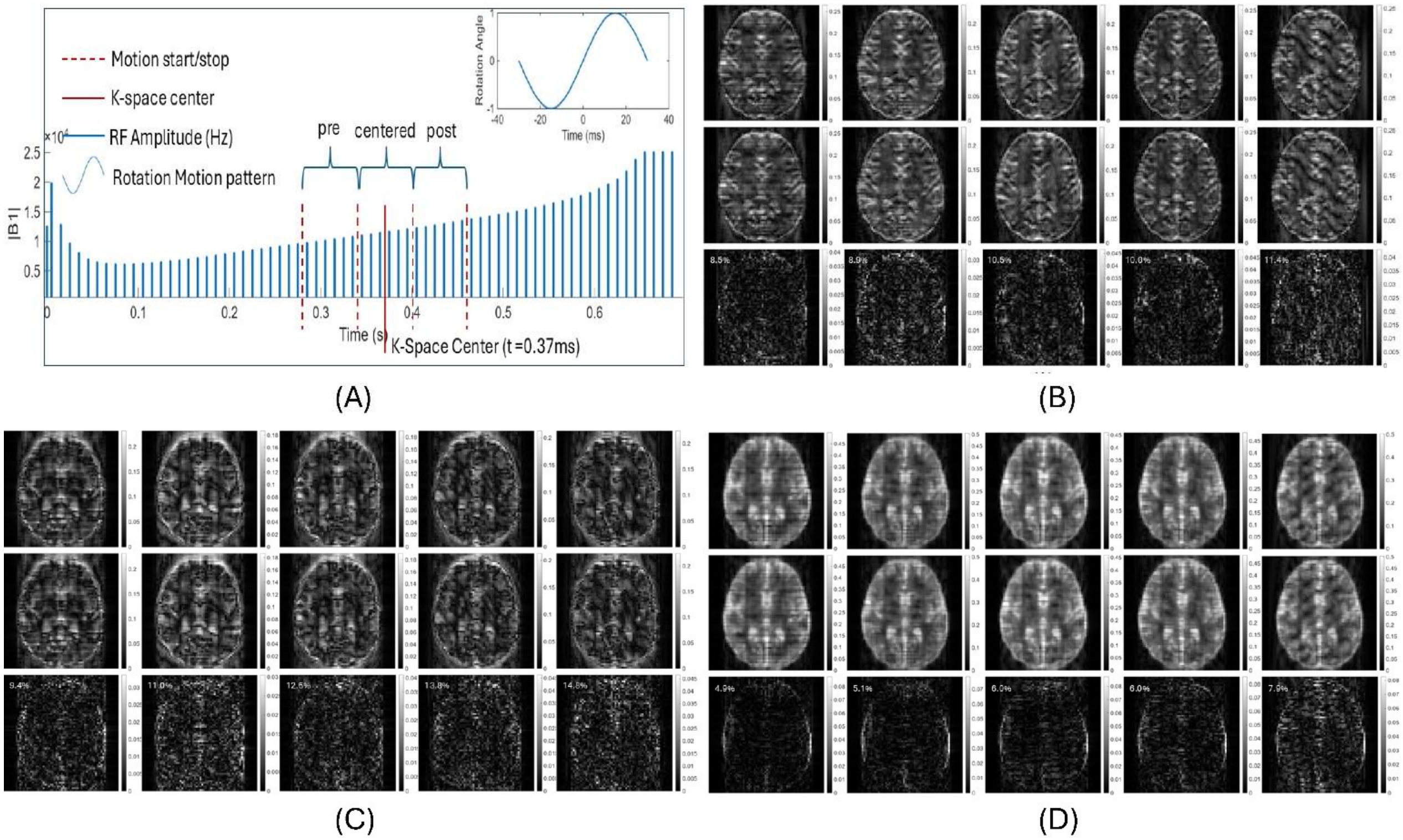

**FIGURE 4. Effects of rotation amplitude and timing during single shot TSE simulation of the BrainWeb phantom.** (A) RF pulse train and timing of a 60ms sinusoidal rotation cycle occurring before, centered on, or after acquisition of central k-space. The inset shows the rotation waveform. Each motion cycle spanned approximately six phase encoding lines. The sequence included five dummy echoes followed by 64 phase encoded acquisitions, producing a 64 × 64 image matrix. (B–D) Results for motion occurring before (B), centered on (C), and after (D) central k-space acquisition. Rotation amplitudes increase from 2° to 10° in 2° increments from left to right. EPG reconstructions, Bloch reconstructions, and error maps are shown in the top, middle, and bottom rows, respectively. Relative image errors between EPG and Bloch simulations ranged from 8.5% to 11.4% in B, from 9.4% to 14.8% in C, and from 4.9% to 7.9% in D. Individual errors are indicated in the upper-left corner of each error map.

# 5 Discussion

This work compared EPG and Bloch simulations on digital phantoms with incorporated bulk motion. Translational and rotational experiments reproduced artifact patterns observed in the Bloch reference simulations while requiring substantially less computation.

The Bloch reference used first order operator splitting, in which effective field rotation was followed by relaxation and recovery. With sequence segments of approximately 10 microseconds, Strang splitting[17,18] produced no appreciable improvement. Higher order integration[3,19] may be useful for longer segments, stronger or rapidly varying gradients, or more complex motion trajectories.

Finite isochromat sampling contributed to disagreement between the methods. Increasing the Bloch ensemble from 1,000 to $10^6$ isochromats per voxel reduced the five-voxel baseline error from 2.0% to 0.9%, but at substantially greater computational cost.

Motion occurring near the k-space center, along the readout direction, or with large amplitude substantially reduced k-space fidelity, resulting in strong signal attenuation and degraded image quality. Echo phase discrepancies between the EPG and Bloch simulations were observed mainly when motion strongly suppressed the echo signal. Under these conditions, small differences in the complex signal can produce appreciable phase differences. Finite numerical precision may also contribute to the discrepancies, although the effect of 32-bit floating point arithmetic was not evaluated separately.

Both simulators used a voxel center approximation for rotational motion, in which voxel centers followed rigid body trajectories while intravoxel offsets remained fixed in the scanner frame. Their agreement therefore supports the EPG formulation under this shared approximation. Full rigid body rotation also rotates the intravoxel geometry, an effect not represented in the present implementation. Reducing voxel size may reduce the impact of this approximation, at the cost of increased memory use and computation. The present model also omits vasculature, flow, exchange, diffusion, spatially varying macroscopic $B_0$ offsets and $B_1$ inhomogeneity.

In this study, EPG required on average 32s versus 508s for 64 x 64 BrainWeb and 26s versus 60s for the five-voxel 64 x 64 phantom, corresponding to 15.9-fold and 2.3-fold speedups. Because gradients and trajectories were known in advance, motion phases were precomputed and added with negligible runtime overhead. These benchmarks reflect the present MATLAB GPU implementations rather than fully optimized performance.

In conclusion, the Lagrangian EPG framework efficiently simulated bulk translation and voxel center approximations to rigid body rotation during TSE acquisition. Agreement with Bloch simulation supports the motion phase formulation under the shared modeling assumptions. Finite isochromat sampling contributed to residual differences between the simulators, whereas neglected intravoxel rotation limits the physical fidelity of the rotational model. The framework may support studies of motion artifact mechanisms and motion robust acquisition and reconstruction. Prescribed nonrigid motion could be represented by assigning trajectories to smaller material elements, subject to future validation.

Appendix A derives the displacement and velocity based expressions for motion induced phase over a simulation interval. The displacement formulation is in agreement with

# 6 Limitations

The proposed framework has not yet been benchmarked against established simulation platforms, such as KomaMRI[3] and MRzero[20] [6]. Experimental validation on an MRI scanner using a precisely motor-controlled motion phantom or controlled human head motion would be valuable and represents an important direction for future work. Additional simulation results using a gradient-echo (GRE) sequence will be presented in the next version of this manuscript.

# 7 Data Availability Statement

The MATLAB (MathWorks Inc 2026) source code implementing the proposed EPG motion framework, reference Bloch simulations, and digital phantom generation is publicly available at https://github.com/zcglqf/2drfsim (commit cc8523f). The five-voxel and BrainWeb phantoms, motion trajectory generation code, pulse sequence definitions, and additional simulation data supporting this study are included in the repository.

The EPG implementation was adapted from Weigel’s example code for single magnetization EPG evolution (https://github.com/matthias-weigel/EPG) and extended to support multivoxel and motion simulations. The variable refocusing flip angle train was generated using the optimization algorithm developed by Rahbek et al. (https://github.com/sofierahbek/flip-angle-optimization), and the TSE sequence was implemented using MATLAB Pulseq v1.4.2 (https://github.com/pulseq/pulseq).

# 8 Appendix A

This section gives the derivation of the motion induced phase over a simulation interval.

A moving isochromat accumulates phase from $t_1$ to $t_2$ according to

$$\phi(t_2) - \phi(t_1) = \int_{t_1}^{t_2} \boldsymbol{G}(t) \cdot \boldsymbol{r}(t) \, dt. \tag{A1}$$

For stationary isochromat, $\boldsymbol{r}(t) = \boldsymbol{r}(0)$, the accumulated phase due solely to the applied gradient waveform is

$$\phi(t_2) - \phi(t_1) = \int_{t_1}^{t_2} \boldsymbol{G}(t) \cdot \boldsymbol{r}(0) \, dt. \tag{A2}$$

Subtracting Eq. A2 from Eq. A1 removes the phase associated with the stationary reference object, yielding the motion induced phase accumulated over the interval,

$$\Delta\phi_{t_1,t_2} = \int_{t_1}^{t_2} \boldsymbol{G}(t) \cdot (\boldsymbol{r}(t) - \boldsymbol{r}(0)) dt. \tag{A3}$$

Define local k-space coordinate change as

$$\Delta \boldsymbol{k}(t) = \int_{t_1}^{t} \boldsymbol{G}(\tau) \, d\tau,$$

so that

$$\frac{d\Delta \boldsymbol{k}}{dt} = \boldsymbol{G}(t).$$

Then Eq. A3 can be written as

$$\Delta\phi_{t_1,t_2} = \int_{t_1}^{t_2} (\boldsymbol{r}(t) - \boldsymbol{r}(0)) \cdot \frac{d\Delta \mathbf{k}}{dt} \, dt.$$

Applying integration by parts gives

$$\Delta\phi_{t_1,t_2} = [(\boldsymbol{r} - \boldsymbol{r}(0)) \cdot \Delta \boldsymbol{k}]_{t_1}^{t_2} - \int_{t_1}^{t_2} \Delta \boldsymbol{k}(t) \cdot \boldsymbol{v}(t) \, dt.$$

Since $\Delta \boldsymbol{k}(t_1) = 0$, the lower boundary term vanishes. Also, $\mathbf{r}(t_2) - \mathbf{r}(0) = \mathbf{d}(t_2)$, so

$$\Delta\phi_{t_1,t_2} = \Delta \boldsymbol{k}(t_2) \cdot \boldsymbol{d}(t_2) - \int_{t_1}^{t_2} \Delta \boldsymbol{k}(t) \cdot \boldsymbol{v}(t) \, dt. \tag{A4}$$

# References

1. Stöcker T, Vahedipour K, Pflugfelder D, Shah NJ. High-performance computing MRI simulations. *Magn Reson Med*. 2010;64(1):186-193. doi:10.1002/MRM.22406;WGROUP:STRING:PUBLICATION

2. Liu F, Velikina J V., Block WF, Kijowski R, Samsonov AA. Fast Realistic MRI Simulations Based on Generalized Multi-Pool Exchange Tissue Model. *IEEE Trans Med Imaging*. 2017;36(2):527-537. doi:10.1109/TMI.2016.2620961

3. Castillo-Passi C, Coronado R, Varela-Mattatall G, Alberola-López C, Botnar R, Irarrazaval P. KomaMRI.jl: An open-source framework for general MRI simulations with GPU acceleration. *Magn Reson Med*. 2023;90(1):329-342. doi:10.1002/MRM.29635;WGROUP:STRING:PUBLICATION

4. Weigel M. Extended phase graphs: Dephasing, RF pulses, and echoes - pure and simple. *Journal of Magnetic Resonance Imaging*. 2015;41(2):266-295. doi:10.1002/JMRI.24619

5. Hennig J, Weigel M, Scheffler K. Multiecho sequences with variable refocusing flip angles: Optimization of signal behavior using smooth transitions between pseudo steady states (TRAPS). *Magn Reson Med*. 2003;49(3):527-535. doi:10.1002/mrm.10391

6. Weigel M, Schwenk S, Kiselev VG, Scheffler K, Hennig J. Extended phase graphs with anisotropic diffusion. *Journal of Magnetic Resonance*. 2010;205(2):276-285. doi:10.1016/J.JMR.2010.05.011

7. Malik SJ, Teixeira RPAG, Hajnal J V. Extended phase graph formalism for systems with magnetization transfer and exchange. *Magn Reson Med*. 2018;80(2):767-779. doi:10.1002/MRM.27040;CTYPE:STRING:JOURNAL

8. Endres J, Weinmüller S, Dang HN, Zaiss M. Phase distribution graphs for fast, differentiable, and spatially encoded Bloch simulations of arbitrary MRI sequences. *Magn Reson Med*. 2024;92(3):1189-1204. doi:10.1002/MRM.30055;PAGE:STRING:ARTICLE/CHAPTER

9. Endres J, Zaiss M. Analytical simulation of motion in MRI using phase distribution graphs. *2025 ISMRM & ISMRT Annual Meeting*. May 2025. doi:10.58530/2025/4633

10. Holzapfel GA. Nonlinear solid mechanics : a continuum approach for engineering. 2006:455. https://www.wiley.com/en-us/nonlinear-solid-mechanics-a-continuum-approach-for-engineering-p-9780471823193. Accessed August 3, 2026.

11. Guenthner C, Amthor T, Doneva M, Kozerke S. A unifying view on extended phase graphs and Bloch simulations for quantitative MRI. *Scientific Reports 2021 11:1*. 2021;11(1):21289-. doi:10.1038/s41598-021-00233-6

12. Takeshima H. Magnetic Resonance Simulation of Effective Transverse Relaxation (T2*). January 2026. https://arxiv.org/pdf/2601.19246. Accessed August 24, 2026.

13. Collins DL, Zijdenbos AP, Kollokian V, et al. Design and construction of a realistic digital brain phantom. *IEEE Trans Med Imaging*. 1998;17(3):463-468. doi:10.1109/42.712135

14. Layton KJ, Kroboth S, Jia F, et al. Pulseq: A rapid and hardware-independent pulse sequence prototyping framework. *Magn Reson Med*. 2017;77(4):1544-1552. doi:10.1002/MRM.26235

15. Rahbek S, Schakel T, Mahmood F, Madsen KH, Philippens MEP, Hanson LG. Optimized flip angle schemes for the split acquisition of fast spin-echo signals (SPLICE) sequence and application to diffusion-weighted imaging. *Magn Reson Med*. 2023;89(4):1469-1480. doi:10.1002/MRM.29545

16. Bittoun J, Taquin J, Sauzade M. A computer algorithm for the simulation of any Nuclear Magnetic Resonance (NMR) imaging method. *Magn Reson Imaging*. 1984;2(2):113-120. doi:10.1016/0730-725X(84)90065-1

17. McLachlan RI, Quispel GRW. Splitting methods. *Acta Numerica*. 2002;11:341-434. doi:10.1017/S0962492902000053

18. Strang G. On the Construction and Comparison of Difference Schemes. *https://doi.org/101137/0705041*. 2006;5(3):506-517. doi:10.1137/0705041

19. Castillo-Passi C, McGrath C, Fareed K, Blum J, Ennis D. Fast and accurate Bloch simulations using Magnus expansions. In: *International Society for Magnetic Resonance in Medicine*. Cape Town, South Africa: International Society for Magnetic Resonance in Medicine; 2026.